\documentclass[11pt]{article}

\usepackage[utf8]{inputenc}
\usepackage[T1]{fontenc}
\usepackage{amsmath,amssymb,amsthm}
\usepackage{geometry}
\usepackage{booktabs,tabularx}

\usepackage{tikz}
\usetikzlibrary{positioning,fit,arrows.meta,calc,backgrounds, shapes.geometric, positioning, shapes.symbols}
\usepackage{pgfplots}
\usepgfplotslibrary{fillbetween}
\pgfplotsset{compat=1.18}
\definecolor{modfill}{HTML}{AECBE0}   % module fill (light steel blue)
\definecolor{modline}{HTML}{003065}   % module border (navy anchor)

\definecolor{extfill}{HTML}{F1EFE8}   % external input fill (warm gray)
\definecolor{extline}{HTML}{6B6A64}   % external border (neutral, lifted to match)

\definecolor{outfill}{HTML}{A9CDA6}   % output fill (soft green)
\definecolor{outline}{HTML}{3F7A46}   % output border (deeper green)

\definecolor{misfit}{HTML}{C24D26}    % meta-learning loop (coral)
\definecolor{gather}{HTML}{7A3B9E}    % learning loop (blue)
\definecolor{simteal}{HTML}{0F6E56}
\definecolor{wmpurple}{HTML}{534AB7}
\definecolor{purplefill}{HTML}{7F77DD}
\definecolor{basegray}{HTML}{5F5E5A}

\usepackage{soul}
\usepackage{graphicx}
\usepackage{booktabs}
\usepackage{array}
\usepackage{hyperref}

\usepackage{xcolor}
\usepackage[numbers]{natbib}
\usepackage{float}

\usepackage{xcolor}

\newif\ifshowcomments
\showcommentstrue

\newcommand{\definecommenter}[3]{%
  \expandafter\newcommand\csname #1\endcsname[1]{%
    \ifshowcomments%
      \textcolor{#3}{\textsf{\textbf{[#2:}\,##1\textbf{]}}}%
    \fi%
  }%
}

\definecolor{sebpurple}{RGB}{170, 0, 255}
\definecommenter{seb}{Seb}{sebpurple}

\definecommenter{sophia}{Sophia}{green!55!black}
\definecommenter{maarten}{Maarten}{orange!65!black}
\definecommenter{francois}{Fran\c{c}ois}{orange!55!black}
\definecommenter{jose}{José}{blue}
\definecommenter{Doyne}{Doyne}{red}
\definecommenter{eric}{Eric}{purple}
\usepackage{authblk}

\title{A scalable architecture for learning economic world models }
\author[$*$,1]{Arnau Quera-Bofarull}
\author[$*$,1]{Sebastian Towers}
\author[1]{Sophia Davies}
\author[1]{Maarten Scholl}
\author[1]{José Moran}
\author[1,2]{François Lafond}
\author[1]{Luca Mungo}
\author[1,4] {Anton Pichler}
\author[1]{Dan Eichelsdoerfer}
\author[1,2,3]{Eric Beinhocker}
\author[1,2,3]{J. Doyne Farmer}

\affil[1]{Macrocosm Inc.}
\affil[2]{University of Oxford, Institute for New Economic Thinking}
\affil[3]{Santa Fe Institute}
\affil[4] {Vienna University of Economics and Business}
\affil[$*$]{These authors contributed equally.}

\date{\today\\[1em]\begin{center}
\end{center}}

\begin{document}

\maketitle

\begin{abstract}

The economy is an evolving self-organized complex adaptive system for which improvements in prediction and control would enable 
better public policy, business, and financial decisions. Despite this, the accuracy of macroeconomic forecasts has hardly improved in the last fifty years.
While the AI revolution has led to breakthroughs in many other domains, this has not yet happened in economics. This paper discusses the challenges in applying machine learning and inference to economic phenomena and then proposes a methodology for constructing economic world models that can potentially make learning and model development scalable with computation. Our architecture has five elements: (1) an ontology expressing prior knowledge in a shared language for economic entities and interactions; (2) a perception layer connecting the ontology to real-world measurements; (3) a mechanism library with building blocks such as market clearing algorithms and behavioral models; (4) simulators constructed by composing elements in the library; (5) inference engines trained on simulations to infer hidden states and predict outcomes under alternative decisions.  It also has three functional feedback loops: a control loop, a learning loop to improve models within a given family, and a meta-learning loop to guide and evaluate computational search over structural model revisions. Together, these elements couple learning from simulated economies with an evidence-grounded search for better models. We discuss our progress in applying this architecture to electricity markets and sketch how this approach could create a comprehensive model of the global economy.

\end{abstract}

\vfill % Pushes everything below to the bottom of the page

  \begin{flushleft}
    \textbf{Acknowledgements}\\
        We would like to thank Rob Axtell, Nick Bishop, Maria del Rio Chanona, David Hyland, Stephanie Forrest, Cameron Hepburn, David Hirschfeld, Penny Mealy, Melanie Mitchell, Marco Pangallo, Jose Plehn, Silvia Sapora, Druv Sharma, Victor Storchan, Philip Torr, and David Young for valuable comments, and we wish to acknowledge funding from the NSF APTO program, contract number 2403999.
  \end{flushleft}

%\tableofcontents

% ============================================================

\section{Introduction}

The economy\footnote{When we refer to ``the economy'' we mean any economic system, such as electricity markets, housing markets, labor markets, the economy of a particular nation, or the entire global economy.} is a remarkable self-organized complex system that adapts, learns, grows, evolves and self-regulates as it is shaped by human decision making \cite{bednarEconomyEvolvingComplex2025}. It is complicated and heterogeneous: There are billions of diverse households, hundreds of millions of firms spanning seven orders of magnitude in size, operating in thousands of sectors and many geographies, with on the order of ten billion links in their collective supply networks  \cite{pichlerBuildingAllianceMap2023} and many trillions of interlinking contracts \cite{farmer2024making}. It is also complex: Aggregate behaviors like growth, recession and technological progress emerge from the collective interactions of all these diverse agents, whose behaviors depend on each other. As a result, the economy is intrinsically non-stationary, with statistical properties that frequently shift as it evolves and as technologies, institutions, and regulations change. 

The problems of greatest interest are control problems, which require predicting how the economy will respond to possible actions. These include actions by governments (e.g., setting interest rates, introducing tariffs), businesses (e.g., new investments, changing a supply chain) and consumers (e.g., changes in preferences). The complex and complicated nature of the economy and the fact that the historical record is shaped by many prior control decisions (like changes in interest rates) and idiosyncratic external shocks (like the COVID pandemic) are challenging for conventional methods, which dramatically simplify the representation of the economy, ignoring its complexity.
% As shown in Figure 1, 
Our ability to forecast aggregate quantities like GDP growth has hardly improved over the last fifty years, and the best theoretically based methods cannot outperform simple linear time series models \cite{castleForecastingEssentialIntroduction2019,fildes2002state,reifschneider2019gauging,binder2024central}. In contrast, during the same period, the cost of computation dropped by a factor of about $10^{7}$. The accuracy of economic forecasting has evidently not benefited from the enormous increase in computational power.

% \begin{figure}
%     \centering
%     \includegraphics[width=0.9\linewidth]{figures/moore's_law_gdp_forecast_visual.png}
%     \caption{Economic forecasting accuracy compared to Moore's law.  While Moore's law has lowered costs of computation by a factor of ten million since 1970, the improvements in economic forecasting accuracy have been negligible.  \DF{I want to replace this with a plot of computational cost vs. time and plot the economic forecast error a little differently.}}
%     \label{fig:placeholder}
% \end{figure}

We believe that there are two key reasons why macroeconomic forecasting has not improved: 
\begin{enumerate}
    \item Aggregate quantities such as GDP do not contain the causal information needed to predict their own evolution.
    \item Conventional approaches in macroeconomics do not operate at the scale where causality happens and are not suited to take full advantage of AI.
\end{enumerate}
 
%(See Appendix B.)  
To address (1), \textit{we need to model the economy at the fine-grained micro level} where causality operates---at the level of individual firms, assets, products and households, as is done in agent-based modeling \cite{axtellAgentBasedModelingEconomics2025}.  This has the added benefit that there is vastly more data at the micro level than the macro level.  The failure of mainstream macroeconomics stems in part from the difficulty of incorporating causal mechanisms at the aggregate level.  As a result, the causes of fundamental macroeconomic phenomena such as inflation, long-term interest rates, growth and unemployment remain controversial, even after many decades of effort.

To address (2), the \textit{bitter lesson} tells us that progress in AI has come not from hard-wiring expert knowledge, but rather from general purpose learning methods that \textit{scale with computation} \cite{sutton2019bitter}.    The solutions need to be scalable in three senses:  First, they should scale with compute, so that greater computing power results in more accurate and/or more rapidly obtained solutions.  Second, they should use human effort more efficiently, so that more computation and more experience mean better solutions with the same amount of human labor.  Third, gaining experience in solving a given problem should enable the solution of harder problems.  We seek to generalize successes in higher-frequency, data-rich domains to the more challenging lower-frequency, data-limited domains required to understand the whole economy. 

Our goal here is to build empirically based economic world models\footnote{For other approaches to building economic world models, see \citep{congEconomicWorldModels2025, hanEconomicAgentsAgentic2026,mi2026economic} and \autoref{sec:Comparison_to_Others} for a comparison of our approach to others.} that scale with computation and surpass the performance of traditional economic models.  The definition of a \textit{world model} is debated, but here we define it as a learned causal model of how an environment works that can be used to plan, act and reason \citep{dingUnderstandingWorldPredicting2025a, lecunPathAutonomousMachine, hafnerDreamControlLearning2020, haRecurrentWorldModels2018}. World models have yielded advances for control problems in domains such as robotics and self-driving. However, training world models using ML requires very large amounts of machine-legible data.  With a few exceptions, such as high-frequency finance or credit scoring, most problems in economics have slow data generation rates, making the available data corpus too small for current methods for constructing world models to work on their own. 

Data limitations are compounded by the fact that interventions or shocks may move the economy into regimes that have never been seen before,  and that the lack of relevant history means that they cannot be understood by simply fitting time series models with a machine learning algorithm. As a result, building world models in economics presents challenges in comparison to data rich problems like image recognition, language generation or weather forecasting.

Here we propose a framework that solves these problems by incorporating extensive prior knowledge about the structure of the economy in a semi-automated manner and utilizing it for simulation and inference. Our architecture consists of five elements, which constitute the world model: (1) an ontology describing the grammar of economic interactions; (2) a perception layer that translates observations into feasible states; (3) a mechanism library containing reusable model elements such as market clearing algorithms and behavioral models; (4) simulators that draw from the library and compose mechanisms to capture the known causal structure of the economy and incorporate prior knowledge in terms easily understandable by humans; (5) inference engines that facilitate statistical inference for a variety of different purposes.  The framework operates using three functional feedback loops: (1) a control loop that makes predictions and recommends actions; (2) a learning loop that improves models within a given model class, e.g., by fitting parameters; and (3) a meta-learning loop that can alter the model class by expanding the mechanism library and proposing and testing new combinations of mechanisms.  A key aspect of this framework is the pairing of inference engines and simulators, which can be thought of as dual representations of (approximately) the same model; this is common practice in simulation-based inference \cite{cranmerFrontierSimulationbasedInference2020b,dyerBlackboxBayesianInference2024}. The simulator provides a representation that is easy for humans to understand, while the inference engine is a representation that makes it possible to estimate parameters and current states of the simulator, as well as to perform many other tasks.  We call this the COSMIC architecture, for Combinatorial Ontology and Simulation-based Modeling for Inference and Control.

% We are implementing this architecture in a platform called MERLIN (Multi-agent Economic Reinforcement Learning Inference Network). 
We illustrate the COSMIC approach with the example of modeling electricity markets, which illustrate the typical economic problem in which each individual agent plans, knowing that others are also planning. This happens on timescales ranging from minutes, for formulating bids and offers, to years, for making long-term investments.  Markets ultimately select the most profitable plans within boundaries set by physical and institutional constraints. World models like those we propose here can provide system-level analysis with approximations of everyone's individual plans included, thereby taking competition into account and reducing uncertainty.  

Electricity markets also provide a good example of a system whose future evolution is not well characterized by past data.  This is because the system configuration of generation assets, demand and the grid change frequently. The statistical properties of the market shift whenever the system configuration changes, making market outcomes such as prices intrinsically non-stationary.  The causal models we describe here make it possible to track configuration changes in order to understand regime shifts from first principles---this is possible because the model takes changes in the system configuration as explicit inputs and incorporates them every time they happen.  The ability to successfully model historical changes in system configurations facilitates planning because it provides confidence that the model can also successfully predict the likely outcome of counterfactual system configurations, such as adding a new data center.  

In recent years, quantitative economic agent-based models that operate on a granular scale and capture causality by modeling from the bottom up have been successfully applied to problems such as housing bubbles, financial bubbles, or the impact of COVID on the British economy \cite{farmer2024making, axtellAgentBasedModelingEconomics2025}. However, so far such efforts require a great deal of hand labor, limiting the rate of progress.  In this vision paper we bring together diverse elements from machine learning to lay out how compute can accelerate this research program.  This could better leverage human labor in order to dramatically improve the accuracy and scope of granular economic modeling, with the ultimate goal of creating realistic, detailed and more accurate models of the entire global economy that provide better insight into the causes of key economic phenomena.  

\section{Why economic world models are difficult to learn}

So far, developing good world models has required experience that can be used for learning.  World models in other domains such as robotics can draw on large collections of recorded activity, such as videos showing how objects move and respond to actions, and can gather further experience by interacting with the real environment or a simulator \citep{bruceGenieGenerativeInteractive2024,assranVJEPA2SelfSupervised2025}. In games, experiments can be repeated cheaply and the environment can be reset \citep{schrittwieserMasteringAtariGo2020,yeMasteringAtariGames2021}.  This is not possible for most economic phenomena. We cannot, for example, build power plants or data centers simply to see what happens, nor repeat the same investment under different conditions.

%\arnau{We may be missing stating an important thing here, which is that you can't model the economy as a passive environment. That is the difference between a world model and another kind of machine learning model: you explicitly model the impact of your own action.}

% Foundation models offer another possibility. Language models and dedicated time-series foundation models can learn predictive patterns across datasets and apply them to new forecasting problems \citep{gruverLargeLanguageModels2024,ansariChronosLearningLanguage2024,TimesFM3ZeroshotFoundation}.  While the corpus of text data related to the economy is huge, 
% %its composition may be of limited use as sampling shows around half 
% a large portion is news articles, personal blogs, social media posts, and product pages, rather than measurements of economic states \cite{wettigOrganizeWebConstructing2025}.  So far, applications of ML to economic time series forecasting and applications of LLMs to predicting economic phenomena have not yielded practically useful results
% %produced only limited results 
% (we discuss this further in Appendix A.[x]).

Another challenge is that machine learning requires large data sets, which are often lacking in economics because data generation rates are slow.  In aggregate macroeconomics, for example, there have been only twelve U.S. business cycles since World War II, corresponding to about 320 quarterly observations.  Individual markets may yield substantially more data: The New York Stock Exchange has roughly a billion transactions per year and the U.S. residential real estate market has around 5--6 million transactions per year.  Electricity markets generate on the order of a million price measurements per year, while the available generation and demand assets change more slowly, on a timescale of months to years. Thus, while some domains in economics provide ample data, others do not, making it challenging to use the tools of machine learning effectively.

The economy is not a passive environment that operates independently of humans---it is one in which we routinely make system-changing interventions.  Even when there are large data sets, accurate forecasts under normal conditions do not establish how the economy will respond to a new investment, policy, or technology.  Even if a time-series model could learn how demand and electricity prices have moved together in the past, it would struggle to capture how the rapid growth in data centers will move us into new territory as generation, network congestion, prices and capital investment change to degrees not experienced in the historical record.    The difficulties are further compounded by the fact that economic agents learn and adapt. A change in policy may change how people form expectations and make decisions, so that behavioral relationships estimated before the change give the wrong predictions afterward. This problem is known as the \textit{Lucas critique} \citep{lucasEconometricPolicyEvaluation1976} (see section \ref{sec:Lucas_Critique}). %Historical evidence remains useful: Under suitable assumptions, observed responses to policy shocks can be used to evaluate alternative policy rules \citep{NBERw30358}. But we need to distinguish relationships that persist from those that change as agents adapt.

% We should also note that, despite the Lucas critique, there are many situations where agent behavior is sufficiently invariant that detailed models of learning and decision-making are unnecessary. Simple rules may be sufficient when they capture the responses that matter and the same rules continue to be used before and after an intervention.  Agent-based models, for example, have used combinations of simple behavioral rules and institutional and regulatory constraints to accurately model and explain financial leverage cycles. \citep{aymannsDynamicsLeverageCycle2015}. There are also situations where institutions constrain outcomes so strongly that individual behavior doesn't matter -- for example, models with random order placement robustly predict some market properties \citep{farmerPredictivePowerZero2005}.  While in these situations the Lucas critique is not a limiter on prediction accuracy, when outcomes depend strongly on how agents adapt, the model must capture changes in behavior and their economic impacts.

%I have put the above paragraph back in with some clarifying edits because without it, it sounds like we have no answer to the Lucas critique.

% %In such circumstances, some choices may remain preferable across a wide range of plausible situations, and 
% In these situations the Lucas critique is not a problem.  
% But when outcomes depend critically on how agents adapt, the model must capture changes in behavior and their economic impacts.

Finally, the economy is often buffeted by outside events that can dramatically change economic outcomes.  For example, on August 3, 2026, the governor of Texas declared a moratorium on the construction of new data centers.  Predicting this would have required a model for politics, which is beyond our scope here. However, an economic world model can still be used to understand what the economic consequences of such a moratorium would be, or to support planning by analyzing the future economic and environmental impacts of new data centers under various scenarios for the moratorium's duration and scope.   This example illustrates the general point that the economy will always be affected by outside events, such as wars, pandemics, natural disasters, the appearance of a new technology, or political decisions.  An economic world model cannot predict these events, but it can still be useful by modeling their economic and environmental consequences, and it can potentially predict changes that are generated from within the system, such as financial crises.  

\section{The economy as a ``gray box'': maximal use of prior knowledge}
\label{sec:gray-box}

Although all of the factors discussed in the previous section present challenges, there are other aspects of the economy that make building world models easier than in other domains.  Because the economy is built by human actions, in most cases we know a great deal about its institutions and how they work.   Markets follow specified procedures, contracts define obligations, and laws and regulations constrain what firms and households can do. Accounting identities constrain financial flows (for example by enforcing budget constraints), while production and infrastructure obey physical laws. In electricity markets, for example, known procedures determine dispatch and set prices based on bids, demand and the operating conditions of the grid. We do not need to rediscover these procedures from historical prices because we know them.  In contrast with fields like cell biology, where the elementary mechanisms are difficult to observe and need to be discovered, our substantial prior knowledge of the economic institutions that mediate economic outcomes makes economics simpler, at least in this respect.

The known parts of the economy exist side-by-side with the unobservable and unknown parts of the economy.  This leads us to regard the economy as a \textit{gray box}:  Parts of it are ``white'', with known rules, constraints and observable or predefined microscopic features, while others are ``black'', i.e., unknown or unobservable\footnote{There is also a poorly documented shadow economy, e.g., illegal activity, but that is not our main concern here.}, e.g., because we lack measurements or they depend on factors such as human behavior that are not well understood.   Learning a good world model of the economy benefits from embedding the known parts of the economy in the model, which makes it possible to concentrate effort and learn the best possible model of the uncertain parts.  This is for two key reasons:   (1) When there is less to learn, the aspects of the economy that \textit{must} be learned can be learned with less data and (2) the known structure of the economy strongly shapes behavior and has predictive value in and of itself.  
%(Note that while the simulator is a white box representation and the inference engine a black box representation, both of them contain the white and black box parts of the economy.)

This might raise concerns about the \textit{bitter lesson} \cite{sutton2019bitter}.  By hard-wiring knowledge, are we preventing learning from doing its job?  The key here is that we are not incorporating expert opinions about complicated phenomena like behavior; rather we are only building in institutional mechanisms and the observable ``white'' parts of the economy that are well understood, enabling us to do a better job of learning the ``black'' parts of the economy that are poorly understood and must be learned.

Many economic processes, such as the rules for auctions, are known exactly and are easily incorporated into an ontology.  By contrast, specific behaviors, which are typically context-specific and unknown \textit{a priori}, must instead be inferred.  To cope with the problem of limited empirical data, we follow a strategy that partially resembles that used in training AlphaZero \cite{silver2018general}, which employed a simulator with the rules of Go hard-coded and then trained with self-play.  Similarly, we hard-code known economic rules in an ontology and generate large amounts of simulated data that is used to train an inference engine.  However, unlike in Go, we have to cope with the fact that the rules are only partially known, and we must infer the remaining unknown parts of the economy from empirical data.  Also, unlike Go, the ``rules of the game'' of the economy change as regulations, institutional structures, policies, and other constraints evolve.  Fortunately, these evolve relatively slowly and can be incorporated in the ontology and simulators as they change, and the model can be retrained as needed.

\section{Building an economic world model}

We now describe how to build and use a world model using a combination of known structure and uncertain mechanisms following the COSMIC architecture described above.  We illustrate the approach using one of many economic problems that can be analyzed in this framework, namely the problem of predicting prices in the electricity market in Texas.  Because Texas is an electricity island within the United States, it provides a relatively simple starting point.  We begin by describing a model to predict daily operating decisions and later consider investments such as adding data centers.  We have chosen this problem because it is a ``light gray'' example of an economy, with relatively few unobserved components.  Because the system configuration changes frequently, it is intrinsically non-stationary, which poses challenges for standard time series methods, including purely data-based machine learning.  We have successfully built an accurate simulation of the Texas market by hand and shown that its price predictions can beat state-of-the-art foundation models; this paper presents a vision of how machine learning might be used to improve on this and build such models with much less effort in the future.

The Electric Reliability Council of Texas (ERCOT) operates most of the state's grid and its wholesale electricity market. ERCOT operates a day ahead market that is effectively a betting market in which virtual traders submit bids and offers; the resulting price helps the operator anticipate what generators will be needed the next day.  This is called the \textit{unit commitment problem}.  The \textit{commitment} specifies which generators (\textit{units}) should be brought online, and when this needs to happen.  Much of this problem is already well understood. Generators have operating limits and start-up costs, the network imposes transmission constraints, and market procedures specify how electricity supply is allocated. Unit commitment is typically formulated as a mixed-integer optimization problem using demand forecasts and other supplied inputs.

% ============================================================
%  Figure: the COSMIC architecture -- five elements and three loops.
%  States and parameters are drawn as a dashed oval: they are what the
%  elements act on, not an element of the world model.
%  Needs: tikz libraries positioning, fit, arrows.meta, calc, backgrounds,
%  shapes.geometric; colours modfill/modline, extfill/extline, misfit,
%  simteal, wmpurple, purplefill, basegray (all already in main.tex).
% ============================================================
\newcommand{\loopiconat}[2]{%
  \draw[#2, thick, -{Stealth[length=1.5mm]}] ($(#1)+(0.17,0.0)$) arc[start angle=0, end angle=150, radius=0.17];
  \draw[#2, thick, -{Stealth[length=1.5mm]}] ($(#1)+(-0.17,0.0)$) arc[start angle=180, end angle=330, radius=0.17];
}
\begin{figure}[t]
\centering
\resizebox{\linewidth}{!}{%
\begin{tikzpicture}[
  box/.style  ={rectangle, rounded corners=2pt, thick, align=center, inner sep=4pt, font=\small, minimum height=0.95cm},
  ext/.style  ={box, draw=extline, fill=extfill, text width=2.8cm},
  mod/.style  ={box, draw=modline!75, fill=modfill!40, text width=3.0cm},
  sim/.style  ={box, draw=simteal, fill=simteal!14, very thick, text width=3.0cm},
  wm/.style   ={box, draw=wmpurple, fill=purplefill!32, very thick, text width=3.0cm},
  loop/.style ={box, draw=misfit, fill=misfit!10, text width=3.0cm},
  stt/.style  ={ellipse, draw=basegray, dash pattern=on 2.4pt off 1.8pt, thick,
                fill=white, align=center, font=\small\itshape, inner sep=2pt,
                text width=2.3cm, minimum width=3.6cm, minimum height=1.45cm},
  flow/.style ={-{Stealth[length=2.4mm]}, thick, draw=basegray},
  iflow/.style={-{Stealth[length=2.4mm]}, thick, draw=wmpurple},
  cflow/.style={-{Stealth[length=2.4mm]}, thick, draw=misfit},
  oflow/.style={-{Stealth[length=2.0mm]}, thin, draw=modline, dashed},
  lbl/.style  ={font=\footnotesize\itshape, text=basegray, inner sep=1.5pt},
  v/.style    ={rotate=90},
  ilbl/.style ={lbl, text=wmpurple},
  clbl/.style ={lbl, text=misfit},
  olbl/.style ={lbl, text=modline},
  head/.style ={font=\footnotesize\scshape, inner sep=2pt},
]
% ---------- row 1 ----------
\node[mod] (lib)  at (1.60,8.40) {Mechanism library};
\node[sim] (sim)  at (6.60,8.40) {Simulators};
\node[wm]  (wmod) at (11.90,8.40) {Inference engine};
\node[ext, text width=2.6cm] (agent) at (20.70,8.40) {Decision maker};
% ---------- row 2 ----------
\node[mod, text width=3.4cm] (ont)    at (2.60,5.00) {Ontology};
\node[stt]                   (states) at (9.00,5.00) {states and parameters};
\node[mod] (perc) at (15.60,5.00) {Perception};
% ---------- row 3 ----------
\node[loop] (rev)  at (6.60,1.80) {Revise};
\node[loop] (diag) at (15.60,1.80) {Diagnose misfit};
\node[ext] (world) at (20.70,1.80) {Real economy};

% ---------- regions ----------
\coordinate (wmNW) at ($(lib.west |- sim.north)+(-0.45,2.10)$);
\coordinate (wmSE) at ($(perc.south east)+(0.40,-0.45)$);
\begin{scope}[on background layer]
  \node[draw=modline!40, fill=modfill!10, rounded corners=10pt, thick, inner sep=0pt,
        fit=(wmNW) (wmSE)] (wmbox) {};
  \node[draw=wmpurple!45, fill=purplefill!9, rounded corners=8pt, thick, inner sep=0pt,
        fit={($(sim.north west)+(-0.65,1.55)$) ($(wmod.south east)+(0.35,-0.70)$)}] (innerbox) {};
  \node[draw=misfit!60, fill=misfit!5, rounded corners=8pt, thick, inner sep=0pt,
        fit={($(rev.north west)+(-0.35,0.30)$) ($(diag.south east)+(0.35,-0.90)$)}] (outerbox) {};
  \node[draw=extline!70, fill=extfill!60, rounded corners=8pt, thick, inner sep=0pt,
        fit={($(agent.north west)+(-0.35,0.95)$) ($(world.south east)+(0.35,-0.30)$)}] (ctrlbox) {};
\end{scope}
\begin{scope}[on background layer]
  \draw[rounded corners=2pt, draw=simteal!35, fill=simteal!6]  ($(sim.south west)+(-0.30,0.30)$) rectangle ($(sim.north east)+(-0.30,0.30)$);
  \draw[rounded corners=2pt, draw=simteal!55, fill=simteal!10] ($(sim.south west)+(-0.15,0.15)$) rectangle ($(sim.north east)+(-0.15,0.15)$);
\end{scope}
\node[head, text=modline!85, anchor=west] at ($(wmbox.north west)+(0.30,-0.30)$) {world model};
\node[head, text=wmpurple, anchor=west] at ($(innerbox.north west)+(0.30,-0.30)$) {inference engine paired with simulators};
\coordinate (barl) at ($(sim.north west)+(-0.30,0.40)$); \coordinate (barr) at ($(wmod.north east)+(0,0.40)$);
\draw[{Stealth[length=1.8mm]}-{Stealth[length=1.8mm]}, thick, draw=wmpurple!70] (barl) -- (barr);
\node[ilbl, anchor=south west, inner sep=1pt] at ($(barl)+(0.15,0.02)$) {simulator rollouts};
\node[ilbl, anchor=south east, inner sep=1pt] at ($(barr)+(-0.15,0.02)$) {learned prediction};
\coordinate (ii) at (4.80,7.45); \loopiconat{ii}{wmpurple}
\node[head, text=wmpurple, anchor=west] at ($(ii)+(0.22,0)$) {learning loop};
\coordinate (oi) at ($(outerbox.south west)+(0.33,0.30)$); \loopiconat{oi}{misfit}
\node[head, text=misfit, anchor=west] at ($(outerbox.south west)+(0.55,0.30)$) {meta-learning loop \enspace revise against the real economy};
\coordinate (ci) at ($(ctrlbox.north west)+(0.33,-0.30)$); \loopiconat{ci}{extline}
\node[head, text=extline, anchor=west] at ($(ctrlbox.north west)+(0.55,-0.30)$) {control loop};
\node[head, text=extline, anchor=west] at ($(ctrlbox.north west)+(0.55,-0.62)$) {act $\cdot$ observe};

% ---------- learning loop ----------
\draw[flow]  (lib) -- node[lbl, above=2pt] {compose} ($(sim.west)+(-0.30,0)$);
\draw[iflow] ($(sim.east)+(0,0.16)$)  to[out=20, in=160]  node[ilbl, above=2pt] {train} ($(wmod.west)+(0,0.16)$);
\draw[iflow] ($(wmod.west)+(0,-0.16)$) to[out=200, in=-20] node[ilbl, below=2pt] {test}  ($(sim.east)+(0,-0.16)$);

% ---------- ontology, states ----------
\draw[oflow] (lib.south |- ont.north) -- node[olbl, v, above=2.5pt] {types} (lib.south);
\draw[oflow] (ont.east) -- node[olbl, above=2pt, pos=0.40] {declares types} (states.west);
\draw[flow]  (states.128 |- sim.south) -- node[lbl, v, above=2.5pt] {acts on} (states.128);
\draw[oflow] (states.42 |- wmod.south) -- node[olbl, v, above=2.5pt] {beliefs over} (states.42);

% ---------- perception ----------
\draw[flow] ($(perc.west)+(0,0.37)$) -- node[lbl, above=2pt, pos=0.50] {initialise} (states.12);
\draw[flow] (states.-12) -- node[lbl, below=2pt, pos=0.50] {observation model} ($(perc.west)+(0,-0.37)$);
\coordinate (cx) at ($(perc.north)+(-1.1,0)$); \coordinate (cy) at ($(wmod.south)+(0.7,0)$);
\draw[flow] (cx) -- node[lbl, v, above=2.5pt, pos=0.50] {condition} (cx |- 0,6.90) -- (cy |- 0,6.90) -- (cy);
\coordinate (dx) at ($(wmod.south)+(1.3,0)$); \coordinate (dy) at ($(perc.north)+(0.3,0)$);
\draw[cflow] (dx) -- (dx |- 0,7.30) -- (dy |- 0,7.30) -- node[clbl, v, above=2.5pt, pos=0.62] {predictions} (dy);
\draw[cflow] (perc) -- node[clbl, v, above=2.5pt] {compare} (diag);

% ---------- control loop ----------
\draw[iflow] (wmod.east) -- node[ilbl, above=2pt, align=center, pos=0.36] {predictions under\\candidate actions} (agent);
\coordinate (kx) at ($(agent.south)+(0.6,0)$);
\draw[flow] (kx) -- node[lbl, v, below=2.5pt] {act} (kx |- world.north);
\coordinate (ox) at ($(world.north)+(-0.6,0)$);
\draw[flow] (ox) -- (ox |- perc.east) -- node[lbl, above=2pt, pos=0.22] {observe} (perc.east);

% ---------- meta-learning loop ----------
\draw[cflow] (diag) -- (rev);
\draw[cflow] (rev.north) -- node[clbl, v, above=2.5pt, pos=0.28] {recompose} (rev.north |- sim.south);
\coordinate (ex) at (3.40,5.00);
\draw[cflow] ($(rev.west)+(0,0.20)$) -- (ex |- 0,2.00) -- node[clbl, v, above=2.5pt] {extend} (ex |- ont.south);
\coordinate (lx) at (0.60,0);
\draw[cflow] ($(rev.west)+(0,-0.20)$) -- (lx |- 0,1.60) -- node[clbl, v, above=2.5pt] {new mechanisms} (lx |- lib.south);
% ---------- legend ----------
\draw[flow]  (18.95,10.75) -- (19.75,10.75); \node[lbl, anchor=west] at (19.85,10.75) {process};
\draw[oflow] (18.95,10.35) -- (19.75,10.35); \node[lbl, anchor=west] at (19.85,10.35) {structural relation};
\end{tikzpicture}%
}
\caption{The COSMIC architecture for building economic world models.  It consists of five building blocks:  The \textit{ontology }defines what is possible; the \textit{perception layer} maps observations into model states; the \textit{mechanism library} contains reusable components such as market clearing algorithms and behavioral models; the \textit{simulator} draws mechanisms from the library and composes them, and the \textit{inference engine} performs statistical inference for a variety of different tasks, including setting parameters and inferring the current state.  All of these operate on the states and parameters, shown as a dashed oval.  There are three loops:  The \textit{control loop }is just the operation of the model as it generates actions based on the current state; the \textit{learning loop} trains and tests the inference engine on simulations; and the \textit{meta-learning loop} analyzes discrepancies with the real economy to revise the model. Solid arrows are processes (computation, data flow, revision); dashed arrows are structural relations between components. Arrow color marks the loop: black for the control loop, purple for the learning loop and red for the meta-learning loop.}
\label{fig:framework}
\end{figure}
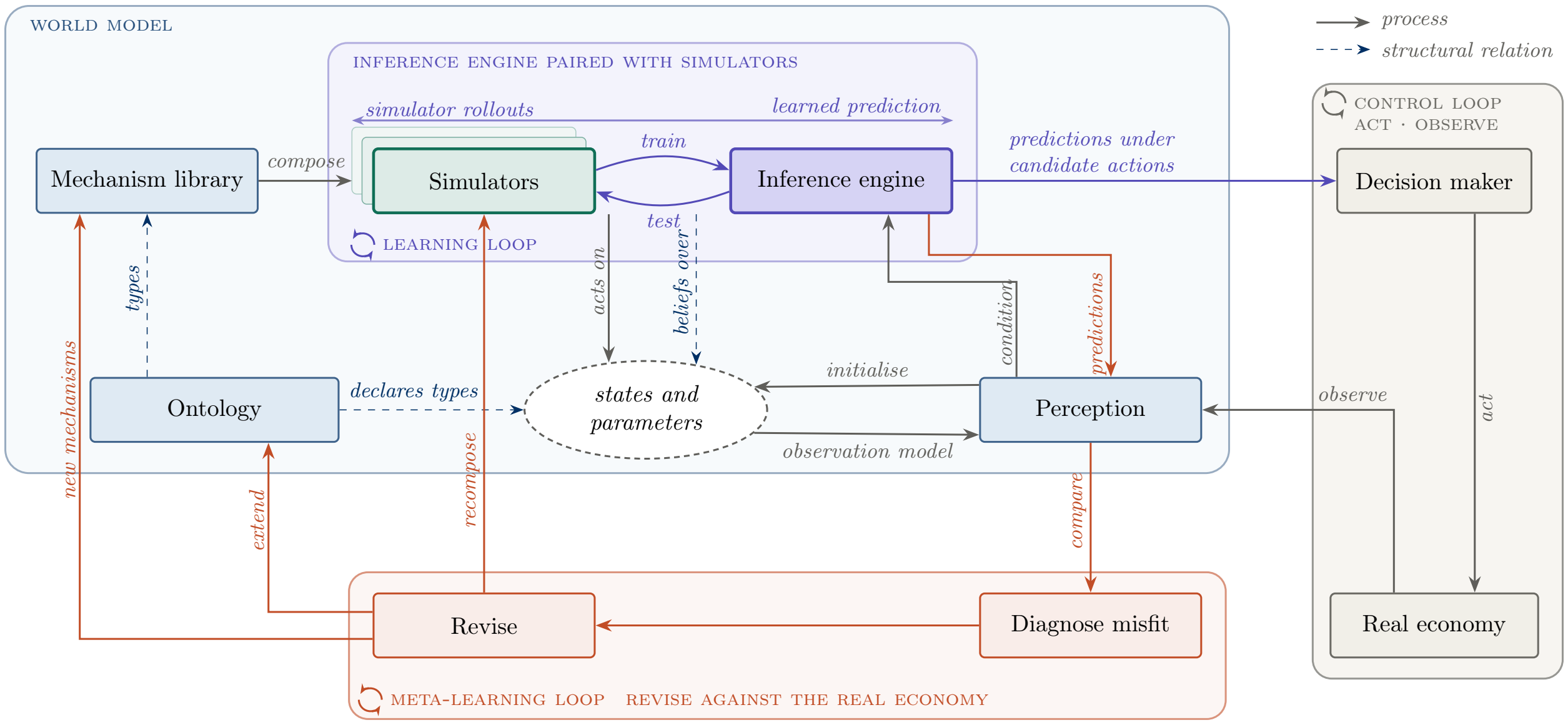

However, the conditions under which a commitment will operate are uncertain. Tomorrow's demand, renewable generation, equipment failures, and participants' offers are not fully known when the decision is made. Committing unnecessary generation incurs costs, while insufficient capacity risks interruptions to homes and businesses. Because this decision is made under uncertainty, it is necessary to compare unit commitments across plausible conditions, taking account of their consequences. While established optimization methods simply enforce known constraints and compare plans to produce a decision, the world model we have built predicts the probability that different unit commitments might be chosen based on the likelihood of the uncertain factors that they depend on.  This can then be used to predict electricity prices.

Unit commitment decisions must be updated as new information arrives. A revised demand forecast or an unexpected generator outage may change which unit commitment is preferred. The problem is therefore one of sequential decision-making under partial observability: the operator acts using incomplete information, receives new observations, and adjusts the plan. %This can be formulated as a partially observable Markov decision process (POMDP).

 We first introduce the components of the model, then explain how these processes work together.

\subsection{The components of the world model and their roles}

% ============================================================
%  Figure: the ontology as a declared language
%  Needs: tikz libraries calc, backgrounds; amssymb (\checkmark);
%  colours modline, extfill, outfill/outline, simteal, misfit,
%  basegray.
% ============================================================
\begin{figure}[t]
\centering
\providecommand{\kw}[1]{\textcolor{simteal}{\bfseries #1}}
\providecommand{\ty}[1]{\textcolor{modline}{#1}}
\providecommand{\un}[1]{{\normalfont\itshape\textcolor{basegray}{#1}}}
\providecommand{\yes}{\textcolor{outline}{$\checkmark$}}
\providecommand{\no}{\textcolor{misfit}{$\boldsymbol\times$}}
\begin{tikzpicture}[
  code/.style ={rectangle, rounded corners=3pt, draw=basegray!45, fill=extfill!55,
                align=left, inner sep=6pt, font=\ttfamily\scriptsize,
                anchor=north west},
  ok/.style   ={code, draw=outline!60, fill=outfill!18},
  bad/.style  ={code, draw=misfit!60, fill=misfit!7},
  ttl/.style  ={font=\small, align=left, anchor=north west},
]

% ============================================================
%  A.  the declared language
% ============================================================
\node[ttl] (ta) at (0.00,6.10) {\textbf{A.}~The declared language};
\node[code] (decl) at ($(ta.south west)+(0,-0.10)$) {%
\begin{tabular}{@{}l@{\hspace{0.55em}}l@{\hspace{0.7em}}l@{}}
\kw{entity}    & Generator &                                        \\
               & node      & : \ty{Node}                            \\
               & capacity  & : \ty{Power} \ \un{[MW]}               \\
               & ramp      & : \ty{Power}/\ty{Time} \ \un{[MW/min]}  \\[2.5pt]
\kw{entity}    & Offer     &                                        \\
               & price     & : \ty{Money}/\ty{Power} \ \un{[\$/MWh]}\\
               & quantity  & : \ty{Power} \ \un{[MW]}               \\[2.5pt]
\kw{relation}  & connects  & \ty{Generator} $\to$ \ty{Node}         \\
\kw{relation}  & offers    & \ty{Generator} $\to$ \ty{Market}       \\[2.5pt]
\kw{system}    & dispatch  & reads \ \ capacity, offers             \\
               &           & writes \ flow, balance                 \\[2.5pt]
\kw{constraint} &           & flow $\leq$ capacity                   \\
\kw{constraint} &           & $\Sigma$ inflow = $\Sigma$ outflow     \\
\end{tabular}};

% ============================================================
%  B.  which operations can be written
% ============================================================
\node[ttl] (tb) at (8.95,6.10) {\textbf{B.}~Which operations can be written};
\node[ok] (good) at ($(tb.south west)+(0,-0.10)$) {\makebox[6.75cm][l]{%
\begin{tabular}{@{}l@{\hspace{0.6em}}l@{\hspace{0.45em}}l@{}}
\yes & submit   & : \ty{Generator} $\times$ \ty{Offer} $\to$ \ty{Market}          \\
\yes & clear    & : \ty{Market} $\times$ [\ty{Offer}] $\to$ \ty{Dispatch}         \\
\yes & dispatch & : \ty{Generator} $\times$ \ty{Power} $\to$ \ty{Flow}            \\
\yes & transfer & : \ty{Node} $\times$ \ty{Node} $\times$ \ty{Power} $\to$ \ty{Flow}\\
\end{tabular}}};

% ============================================================
%  C.  what it prevents
% ============================================================
\node[ttl] (tc) at ($(good.south west)+(0,-0.28)$) {\textbf{C.}~What it prevents};
\node[bad] (evil) at ($(tc.south west)+(0,-0.10)$) {\makebox[6.75cm][l]{%
\begin{tabular}{@{}l@{\hspace{0.6em}}l@{}}
\no & flow(g) := 80 \un{MW} \ \ with \ capacity 60 \un{MW}          \\
    & \ \ \un{violates} flow $\leq$ capacity                        \\[2.5pt]
\no & capacity + storage.energy                                     \\
    & \ \ \ty{Power} + \ty{Energy} \un{: no such operation}         \\[2.5pt]
\no & offers(Load, Node)                                            \\
    & \ \ \ty{Node} \un{is not a} \ty{Market}                       \\
\end{tabular}}};

\end{tikzpicture}
\caption{\textit{A toy ontology for an electricity market.} \textit{(A) Declared language.}
The ontology defines the entities that may appear in a model (generators and offers), their
typed attributes and physical units, relations among entities, the inputs and outputs of a
dispatch system, and constraints such as capacity limits and flow balance.
\textit{(B) Valid operations.} These declarations induce type signatures for admissible
operations: generators submit offers, markets clear offers into dispatches, dispatches map
generator output into network flows, and power may be transferred between nodes.
\textit{(C) Prevented errors.} The same type, unit, relation, and constraint information
rejects invalid models before simulation, including flows that exceed capacity, operations on
incompatible quantities, and relation arguments of the wrong entity type.}
\label{fig:ontology}
\end{figure}

The central purpose of a world model is to make predictions, recommend actions, and update plans.  We call this the \textit{control loop}, akin to taking actions in a Markov decision process. To support it, the world model uses the available information to predict what would happen under different scenarios. \autoref{fig:framework}  illustrates the architecture. The \textit{learning loop} uses observations and simulations to learn how to better perform inference, prediction, and planning within a given model family, improving the control loop. The \textit{meta-learning loop} learns how to improve the family of models from which the learning loop learns, using real outcomes to guide their revision. The structure is nested: the control loop makes predictions and decisions, the learning loop improves predictions and decisions, while the meta-learning loop improves what the learning loop can learn.

The world model needs to describe the system and its possible states. If we are studying an electricity market, we need to know which generators and transmission lines exist, where they are located, how they are connected, and which generators are running or unavailable. An \textit{ontology} specifies the types of entities, their properties, and their possible relationships (see \autoref{fig:ontology}).  A generator has a capacity and a location; a transmission line connects two points in the network with a limit on the current it can tolerate.  The ontology restricts the space of admissible models by specifying the possible entities, their properties and their relationships.  This is done through accounting identities, physical constraints, and institutional rules.  Because it constrains the set of possibilities, it can improve model discovery by making simulator construction easier, preventing hallucinations, and speeding up the learning process, so that it delivers superior results with less data.  

The world model operates on its state, which provides the information needed to determine what can be known about the future evolution of the system at a given time.  For the unit commitment example, it specifies properties such as the current demand, which generators are operating and the current capacity of each transmission line (which can change in time).  Because the information needed to identify the current state is scattered across grid records, equipment reports, and market data, we also need a \textit{perception layer} to convert these data into observations expressed in the entities, properties, and relationships defined by the ontology. Among its many tasks, the perception layer identifies records that refer to the same asset and reconciles units and dates while preserving uncertainty in the measurements. When used in reverse, its corresponding \textit{observation model} translates simulated activity into the records the system would produce, allowing simulated and real outcomes to be compared.

The system's dynamics can be decomposed into \textit{mechanisms}, which are the building blocks or components that make up the system.  These include purely mechanical 
processes such as generator operation or the market clearing algorithm, but it can also include behavioral models, for example to predict the bids and offers buyers and generators will submit in a given situation.  A reusable \textit{mechanism library} contains possible mechanisms, which may include competing mechanisms that play the same functional role, such as alternative bidding strategies. A \textit{simulator} composes these mechanisms to represent the dynamics of the system and to calculate how it responds under given conditions and actions. For example, in our electricity market model, each agent makes a decision and submits a bid or offer, while the market-clearing mechanism matches buyers and sellers and determines prices and profits, and the system operator adjusts the unit commitment as needed to ensure a reliable supply of electricity.  

The mechanism library builds on top of the ontology.  All of the mechanisms must be consistent with the ontology; the mechanisms are an instantiation of behaviors and procedures that are constrained by the ontology.  So, for example, rules that market clearing must obey are specified in the ontology, but the market clearing algorithm obeying these rules lives in the mechanism library. 

%An \textit{inference engine} combines available observations with the model to infer uncertain states, parameters, and mechanisms, and to predict outcomes under specified actions. For example, observed prices and aggregate demand can inform beliefs about unobserved local demand and bidding behavior, and support predictions under alternative generator commitments. The simulator specifies how mechanisms, parameters, and initial states give rise to economic trajectories and observations. The inference engine uses these relationships to infer which hidden conditions could explain the available observations and what outcomes could follow under specified actions, retaining uncertainty across plausible alternatives.

An \textit{inference engine} provides a dual representation of the simulator that performs a variety of different tasks related to statistical inference.  It can be used by itself, for example to make probabilistic predictions about the effect of a given action, or it can be used together with the simulator, e.g., to estimate the distribution of likely parameters or infer the probabilities of current states consistent with the data.  The inference engine is trained by running the simulator many times and using a machine learning method to create a probabilistic representation of the simulator that can be easily (and quickly) queried.  The inference engine can be used to quantify uncertainty, providing a way to cope with the fact that the system will never be fully observed. For electricity markets, for example, we may know that a generator is operating without knowing its exact operating costs or bidding strategy. To predict what would happen under different generation schedules, we therefore need to use available observations to form beliefs about uncertain quantities. Inference engines typically run far faster than simulators, which can be extremely useful when large-scale simulation presents computational challenges.

These components together form a \textit{world model}. The ontology defines how the economy is represented. The perception layer converts available data into observations expressed in this representation, while its observation model translates simulated activity back into the records it would produce. Simulators describe how the economy can evolve, while the inference engine uses these descriptions and observations to infer uncertain conditions and predict outcomes under alternative actions. An AI or human \textit{decision maker} can then use these predictions to compare possible outcomes and decide which actions to take.

\subsection{How the learning loop operates}
\label{sec:learning-loop}

The learning loop uses both real and simulated data to train the inference engine. The process begins by constructing an ontology, populating the mechanism library with one or more mechanisms describing the behavior of each component of the system, and then constructing a simulator by composing a set of mechanisms that can mimic the system.  The next step is to choose a \textit{prior} distribution which summarizes what we know about mechanisms, parameters, and initial states before incorporating empirical observations.  This should incorporate relevant information about the ``white'' components of the economy as well as guesses about the ``black'' components. The inference engine is then trained, using machine learning, on a large number of trajectories that the simulator generates from mechanisms, parameters and initial states drawn from the prior. Because the ontology and mechanism library impose strong structure, even before looking at historical data, a broad prior over parameters can still result in a substantial narrowing of the distribution of possible economic trajectories. Training the inference engine on simulations teaches it to map observations to posterior distributions over possible mechanisms, parameters and states. Applied to real data, it yields a posterior informed by both the structure and the data; if needed, the inference engine can be refined by retraining it, based on simulations with the this posterior acting as a new prior. This can make it possible to produce sensible models with much less data than would be required if modeling \textit{de novo}, without the ontology and the prior. The inference engine can then be used to predict the likelihood of future trajectories of the system under specified actions.  If more data become available, the current posterior can serve as the prior for a further round of updating.

Because the learning loop performs inference within the possibilities defined by the given ontology and mechanisms, it cannot recover a mechanism or state that these descriptions cannot represent, which prevents the hallucination of impossible states. The meta-learning loop, as we explain later, can revise these descriptions to allow the learning loop to consider new possibilities.

Using the unit commitment problem as an example, we first choose a prior over uncertain quantities such as generator availability and bidding strategies, including plausible ranges for bidding markups. Observations of prices, transmission flows, and other operating records then constrain which mechanisms, parameters, and states remain plausible. This uncertainty is carried forward when generating predictions, yielding a posterior predictive distribution under candidate actions.

The inference engine can perform these calculations in multiple ways, drawing on the literature on simulation-based inference and related methods. Promising approaches include variational inference using differentiable simulators, or amortized approaches that learn from simulated examples to perform inference across different observations \citep{cranmerFrontierSimulationbasedInference2020b,quera-bofarullBayesianCalibrationDifferentiable2023,monti2023learning,gloecklerAllinoneSimulationbasedInference2024}. These approaches differ in how much computation they amortize, i.e., in how much computation is performed up front versus how much is performed on the fly.   In some cases, the inference engine estimates uncertain inputs that it passes to the simulator, and the simulator remains in the loop to generate predictions. In other cases, the engine acts as a probabilistic surrogate \citep{cozzi2026learning} that directly answers the inference and prediction queries for which it was trained. This can offer advantages in computational speed and reuse across settings, as we discuss later when considering scaling and transfer.

\subsection{How the meta-learning loop revises the model to better match reality}
\label{sec:outer-loop}

The meta-learning loop uses discrepancies between predictions and observations to identify what is missing and guide changes to the ontology, mechanism library and state space.  If the ontology and mechanism library leave out important economic behavior, the meta-learning loop tries to correct this by modifying the ontology as well as modifying existing mechanisms or introducing new ones.  This goes beyond generalized approaches to inference, which can make predictions more robust to model mis-specification \citep{knoblauchOptimizationcentricViewBayes2022}, but cannot revise the model itself. 

In the electricity example, a fixed-markup bidding rule may be right on average, but underestimate prices during scarcity. Once errors in the inference procedure have been ruled out, this suggests investigating a broader class of mechanisms in which markups change with market conditions, along with other explanations such as unrecorded outages. Each proposed revision must then be evaluated through the learning loop: its parameters and uncertain operating conditions must be inferred before its predictions can be compared with observations. 

When observations cannot distinguish competing explanations, the world model can help us decide what to measure in order to resolve ambiguities. It can predict the possible outcomes of each option and assess how much each would reduce uncertainty about states or mechanisms. We can therefore choose actions both for their immediate benefits and for how much we expect to learn from them, which is a form of \textit{epistemic foraging}.

The resulting observations feed back into the learning loop to update beliefs and predictions. If the available mechanisms still cannot explain them, the meta-learning loop guides further revisions. The revised model then informs the next decision, connecting model development to the continuing control loop. In the next section, we discuss how learning and search can make this process improve with computation.

\section{Scaling with computation}
\label{sec:scaling}

We seek a modeling framework that improves with compute.  In order to do this, we need to automate the process of building economic world models as much as possible, using compute to improve models by making more use of learning in order to tackle new and more ambitious problems. This means scaling each of the learning and meta-learning loops described above.

\subsection{Scaling the learning loop to gain broader simulated experience}
\label{sec:scaling-learning-loop}

More computation can improve the learning loop in two complementary ways: by helping solve more complex inference and planning tasks, and by supporting generalization across tasks and transfer across economic domains such as different electricity, energy, or other markets.

The first benefit is solving more demanding decision problems. In Go, games generated by self-play provide experience of outcomes absent from the historical record, helping a player learn to choose better actions. In electricity markets, a battery operator can use a world model to improve its charging (and discharging) strategy.  A charging strategy necessarily requires a prediction of future prices, which can be provided by the inference engine.  The simulator or inference engine can also be used to generate many trajectories and train an optimal strategy.  Examples from machine learning that provide guidance for how to do this include MuZero, which illustrates planning through tree search with a learned model, and Dreamer, which learns policies from simulated trajectories \citep{schrittwieserMasteringAtariGo2020,hafnerDreamControlLearning2020}. 
Planning can also be formulated as inference, with preferences over outcomes used to infer suitable plans \citep{levineReinforcementLearningControl2018,dacostaActiveInferenceDiscrete2020}.

The second benefit comes from training across a wider range of conditions and tasks. An engine trained to infer hidden conditions, forecast outcomes, and choose actions may learn relationships useful across these tasks. As discussed in \autoref{sec:learning-loop}, the inference engine can learn to answer predictive queries directly, without needing a simulator. In this case, learned predictive capabilities can themselves be reused in new settings. For example, an inference engine trained across varied networks, generation technologies, demand patterns, and market rules in Texas may predict outcomes and propose actions in the California electricity market when supplied with its network, rules, and local observations. The aim is to reuse learned relationships in new combinations, without constructing and running a bespoke simulator for every situation or training a separate engine for each application.

There are precedents for such generalization and transfer. TabPFN provides a concrete example of generalization from synthetic training experience: it is trained on generated tabular datasets, then uses the examples in a new dataset to predict missing outcomes without retraining its network \citep{hollmannAccuratePredictionsSmall2025, mullerTransformersCanBayesian2024}. Physics foundation models learn across simulated physical systems and transfer to new settings \citep{herdePoseidonEfficientFoundation2024,mccabeWalrusCrossDomainFoundation2026}. Neural representation learning and inductive biases provide a basis for understanding how such generalization can occur \citep{wilsonPositionDeepLearning2025}. Our aim is to develop comparable reuse across economic tasks and markets.

\subsection{Scaling the meta-learning loop to achieve automated model development}
\label{sec:scaling-outer-loop}

Automating the meta-learning loop requires constructing and revising the code that implements economic mechanisms, the ontology, and other components of the world model. This connects our approach to \textit{program synthesis}: automatically generating code to meet specified requirements, including agreement between simulated and observed behavior. A central difficulty is finding useful candidates in the enormous space of possible programs. LLMs help by drawing on domain knowledge and existing code to propose plausible mechanisms, and by using feedback about predictive failures to suggest targeted revisions.  AI scientists combine LLM-generated proposals with evaluation and feedback to automate program search and parts of the scientific discovery process \citep{romera-paredesMathematicalDiscoveriesProgram2024,yamadaAIScientistv2WorkshopLevel2025,ghareebMultiagentSystemAutomating2026}.

In our setting, a candidate program is a composition of economic mechanisms. The learning loop infers its uncertain parameters and states, allowing its predictions to be evaluated against observations and the results to guide further proposals. There is considerable previous work indicating that this is feasible:  G-Sim and Pinductor combine inference within candidate models with feedback that guides an LLM in revising their programs, emphasizing parameter fitting and hidden-state inference, respectively \citep{holtGSimGenerativeSimulations2025,sixLearningPOMDPWorld2026}. ModelSMC makes this a probabilistic search: candidate models are represented as particles, proposed and refined by an LLM and weighted using likelihood-based criteria, retaining competing explanations while accounting for parameter uncertainty \citep{wahl2026a}. Model Discovery Agent also selects informative experiments to distinguish competing explanations \citep{murphyModelDiscoveryAgent2026a}.

Additional computation can therefore support more candidate explanations, more accurate inference and evaluation for each, and further rounds of refinement. In the electricity example, a larger compute budget makes it possible to investigate more alternative bidding and outage mechanisms, with their support from observations guiding subsequent search. Computation can also help identify which new measurements would best distinguish the remaining alternatives.

The ontology and modular interfaces support composable model development and simplify search by specifying each mechanism’s inputs and outputs. These specifications allow mechanisms developed for one application to be reused and combined in subsequent models, consistent with related work on mechanistic world models \citep{posnerObservationInsightMechanistic2026a}. The ontology further constrains these combinations by ensuring that operations respect units and preserve accounting identities. %Experience from agent-based economics provides the domain knowledge needed to define these constraints and assess competing explanations \citep{axtellAgentBasedModelingEconomics2025}.

The scaling of the two loops operating together makes computation a driver of progress in economic modeling. As computational resources grow, models will become more capable and cover more of the economy without requiring a proportional increase in manual development.  We believe this could open a path to economic models that improve at a pace much faster than today's largely handcrafted approaches, and may eventually lead to recursive self-improvement.

\section{Discussion}

\subsection{Data, benchmarks and reflexivity}

In our experience, gathering and organizing data is one of the most challenging problems faced in building world models.  LLMs have dramatically accelerated this process, but it still takes substantial effort.  Good data engineering is key, but without continual automation of data processes, data can easily become the bottleneck that limits scaling with compute. Just as scientific research is being aided by AI scientists, there is a need to develop AI data engineers.  In our work this has been progressing organically, but it is not clear how far it can go with present LLMs.  Future improved LLMs are likely to facilitate this. 

Good benchmarks have been key in the development of AI.  In economics the obvious benchmark is prediction.  There are many possible prediction targets, for example electricity prices, the economic impact of supply chain disruptions, or changes in aggregate metrics such as unemployment, which can be measured for many different occupations at national or regional levels.  Because many aspects of the economy change slowly, statistical validation can take a long time.  In this case the best solution is usually to predict as many different things as possible.  While good prediction under current circumstances does not guarantee good predictions about counterfactuals that might occur under policy changes, it provides a much better starting point than the alternative.

One of the main goals of prediction is to alter trajectories to seek better outcomes.  If many firms were to use economic world models such as those described here to guide their strategies, this could alter the trajectory of the economy and potentially make it less predictable.  From a firm's point of view, if this helps improve outcomes, this is a good thing, and from a modeler's point of view this is a good problem to have.

\subsection{How do we address the Lucas critique?}
\label{sec:Lucas_Critique}

As mentioned earlier, a good economic model needs to address the Lucas critique, i.e. it needs to take into account how agents alter their strategies when the economy enters a new regime. The standard approach in structural macroeconomic models is to assume agents have rational expectations, %(see Appendix B.2) 
but this is typically intractable in realistic settings and is usually a poor behavioral model.  

A more behaviorally realistic strategy is to model agent decision-making processes explicitly. For example, in considering whether to build a new electricity asset, firms typically follow an agreed-upon institutional process. They estimate factors such as future demand, expected return on investment and risk with specified hurdles to go forward, and then make decisions with a combination of rules of thumb and subjective judgment.  While subjective judgment is hard to capture, the other parts of the process can be modeled by an algorithm and subjective judgment treated as noise (whose amplitude can be assigned a parameter for the model to learn).  The key point is that, as long as institutional processes remain invariant across different regimes, this provides a behaviorally accurate method for addressing the Lucas critique.

Another alternative is to let the agents in the model evolve and learn. Multi-agent reinforcement learning can potentially model individual agents adapting to policy changes and adapting to one another, while allowing for bounded rationality, differences in information, and risk aversion \citep{zhengAIEconomistTaxation2022,evansLearningCalibratingHeterogeneous2024,brusatin2024simulating,mazumdarTractableMultiAgentReinforcement2025}.  Alternatively, one can co-evolve populations of agents under objective functions such as profit maximization.  To date, most applications are to highly simplified environments. However, as this technique develops and improves, it has the potential to become an important component of economic world models.

Finally, there are many circumstances where individual behavior does not matter.  This could be for many reasons, e.g., because regulations strongly constrain behavior \cite{aymanns2016taming}, because outcomes are invariant under many types of behavior  \citep{farmerPredictivePowerZero2005}  or because other factors such as the production function largely determine the behavior of a firm \citep{pichler2022forecasting}.  

Nonetheless, when outcomes depend strongly on how agents adapt, the model must capture changes in behavior and their economic impacts. The architecture we propose is agnostic with regard to the methods described above and able to incorporate any or all of them as circumstances require.

\subsection{Comparison of COSMIC to other applications of ML to economic modeling and forecasting}
\label{sec:Comparison_to_Others}
The application of ML methods to economic modeling and forecasting is of course not new, but each of the major lines of work to date has run into issues and limitations that our architecture seeks to overcome.

The longest line of work has been applying ML methods to econometric time series forecasting (e.g.,  \cite{annurev:/content/journals/10.1146/annurev-economics-080217-053433}, \cite{hendryEmpiricalModelDiscovery2014}, \cite{varianBigDataNew2014}, \cite{mullainathanMachineLearningApplied2017}, \cite{10.1111/ectj.12097}). While this has improved performance somewhat for short-term forecasts, it has not escaped the fundamental issues of data limitations and shifts in underlying generative processes that our approach addresses.

ML methods are also being applied to solve structural (e.g. DSGE) macroeconomic models with greater real world complexity, including features such as heterogeneous agents and institutional frictions (e.g., \cite{MALIAR202176}).  However, these models are highly constrained by their theoretical frameworks (e.g., agent rationality, market clearing, full employment equilibrium) and cannot explore states where those conditions do not hold. As a result, these models have poor predictive and explanatory performance in real world applications.

LLMs are being applied to utilize the large corpus of text data on the economy. There has been some success in equaling or beating (not very good) human experts in some forecasting tasks e.g., Fed policy \cite{artripCanChatGPTDecipher2024}, and inflation forecasting \cite{faria-e-castroArtificialIntelligenceInflation2024}.  However, such applications often suffer from identification problems and look-ahead bias. The nature of LLM training makes true out of sample testing difficult, expensive, and time consuming.  Furthermore, while text supplies useful prior knowledge, it does not by itself provide the action-conditioned trajectories needed to test such predictions (i.e., the mechanisms encoded in simulators in our architecture). 

And while the economics, finance, and business text corpus is large, approximately 48 percent is news stories, blogs, discussions in social media, and product pages \cite{wettigOrganizeWebConstructing2025}. 
Only a small subset of that corpus is observations about states of the economy, and the
opinions or beliefs in the corpus may or may not correspond to actual states. As discussed, the corpus may not contain adequate information to encode critical constraints in the economy purely through learning, and thus an LLM may predict impossible states, e.g., that violate the rules of accounting or breach physical limits.  In contrast, the COSMIC ontology guarantees that impossible states are never reached.  Finally, the historical corpus only represents a single trajectory and thus only a small sample of the possible economic state space, an issue COSMIC addresses by using a large number of simulation runs to train the inference engine. 

Finally, there are researchers who have proposed paths for constructing economic world models (EWMs), notably Cong et al. \cite{congEconomicWorldModels2025}, Han et al. \cite{hanEconomicAgentsAgentic2026}, and Mi et al. \cite{mi2026economic} whose proposals share some features with ours and differ in others.  The main difference with Cong et al. and Han et al. lies in our emphasis on creating quantitative, empirically validated models.  For this we believe it is essential to use ontologies to incorporate prior knowledge and inference engines to fit parameters, search over the space of possible mechanisms and quantify uncertainty -- elements other EWM proposals do not include.  In contrast, Han et al. emphasize the importance of co-evolving agents; as noted earlier, we agree that this may eventually be useful, but it is not necessary in many circumstances and adds complications that can make matching reality more difficult.  Other problems need to be solved before this approach can be effective.  (The difference between our approach and theirs is apparent by comparing our architecture in \autoref{fig:framework} to that of Han et al. in their Figure 7).  Mi et al. take a step toward empirical modeling but stay much closer to mainstream methods.

\subsection{The key advantages of the COSMIC architecture}

Our approach builds on pre-existing work in simulation-based inference and combines it with elements drawn widely from machine learning.  These elements are not new in and of themselves, but the architecture that combines them is new.  The benefits of our approach include:

\begin{enumerate}
    \item \textbf{A richer prior over economic explanations.} We represent uncertainty over mechanisms and their combinations, as well as parameters. The aim is to better reflect uncertainty about the economy, beyond the alternatives permitted by a particular hand-built simulator.
    \item \textbf{Automated simulator construction and revision.} LLMs propose mechanisms and simulator changes, with empirical evaluation guiding which revisions are retained.
    \item \textbf{Shared structure that enables this process.} The ontology and modular interfaces allow mechanisms to be replaced, recombined, and extended, so development can accumulate across applications.
    \item \textbf{A shared learned system for multiple inference tasks.} Simulated experience trains a model to infer hidden states and mechanisms, forecast outcomes, and evaluate interventions.
    \item \textbf{Learning across economic settings.} Experience in one setting can improve inference in another, including new combinations of familiar components. This is aided by reuse of learned capabilities and creating a mechanism library containing useful building blocks.

\end{enumerate}

Taken together, these benefits could transform the science of economics and help guide the world toward a more prosperous and sustainable future.

\subsection{The path to a global economic world model}

Our ultimate goal is to build a comprehensive global economic world model, which would incorporate all prior knowledge about the economy and be trained on all existing economic data.  It would include tens to hundreds of millions of firms and billions of households.  Any firm would be able to test alternative strategies by querying the model, which would perform a system level analysis, taking into account likely future changes in the economy, such as shifts in demand, and including the likely strategies of other firms.

While this goal is very ambitious, it can be implemented a sector at a time, with benefits that accrue incrementally as each sector is added.  What the model learns about each sector will help it understand new sectors, and as more sectors are added, it can capture interactions between sectors. 
We plan to start in domains where data is abundant and then extend to those with more limited data, and move from short time scales where validation is easier to longer time scales where it becomes more challenging. What we learn from abundant data on short timescales can help us make predictions on longer timescales with fewer independent observations for training and validation.

Returning to our electricity market example, suppose we want to understand what will happen when a new data center is added to the grid.  One can study previous examples, but there are relatively few data points, added under varying circumstances, making it difficult to find good analogs.  Our approach instead begins by building a high frequency model that can be extensively tested by evaluating prediction accuracy on millions of prices and quantities. (ERCOT has on the order of a thousand nodes and clears every five minutes.)  This can also serve as a monthly or annual model by iteratively running it for longer periods of time, using statistical proxies for factors like weather and demand. For a given system configuration, this allows it to estimate average energy prices, revenues of generation assets, and other long term properties.    We can then run counterfactual scenarios, such as adding data centers or increasing the mix of renewables; this can be further extended by modeling the decision making procedures that firms use to make investments, thereby letting the system configuration evolve endogenously.   This makes it possible to simultaneously incorporate the plans of many different firms who might build data centers or construct new generation assets, providing a system-wide perspective.  The model can then be expanded by joining it with models of other parts of the economy, e.g., a model of the AI sector could help assess the likely demand for data centers and a model of the credit sector the availability of financing.  

This same basic approach can be used to analyze strategies in any sector of the economy, ranging from other energy markets to manufacturing, real estate, banking, automotive, electronics, or retail. With the addition of households, labor markets, supply networks, and government and regulatory agents, we can construct a model of the economic system as a whole.  This offers the potential for new insights and better predictions of emergent macroeconomic phenomena such as GDP growth, interest rates, inflation, employment, and credit, with significant potential benefits for policy, business, and society.

Just as LLMs improved dramatically once they could read a sizable portion of the written corpus, we conjecture that something similar could happen here as modules of economic sub-systems are added and learning across modules occurs.  The intuition behind this is that partial models of an economy necessarily require treating its non-modeled parts as stochastic inputs.  In contrast, as modules are added, more causality is modeled and stochasticity can be reduced, with corresponding improvements in forecasting accuracy. A truly global model could include all the causal mechanisms in the economy, making it more deterministic and more accurate.  Such a model would still need stochasticity for external drivers such as politics or climate change, but once the economics is well understood, one could attempt to model these domains as well.

\section{Summary}

Economics is arguably the most important domain in science that has not yet been revolutionized by Moore's Law.  We have presented an analysis of the specific challenges to using ML methods in the creation of economic world models. To overcome these challenges, we have  proposed the COSMIC architecture, which combines an ontology, a perception layer, a mechanism library, simulators and an inference engine, operating via a control loop, with learning and meta-learning loops to improve the model over time.  We have further argued that the performance of the COSMIC architecture can scale with compute and data and make human effort substantially more efficient so that we can build better models more quickly.

To make this architecture tangible, we illustrated it with the example of building a world model of the ERCOT electricity market.  While the example is specific, its gray box characteristics are clear.  There are  known physical assets and constraints, known rules, networks, and institutional structures, known and unknown agent behaviors, and both observable and unobservable variables.  In addition, the system has useful, but limited data, and the potential for structural changes and states outside of historical experience.  While electricity markets exemplify a ``light gray'' branch of the economy, they provide a good place to start, and we have already shown that hand-built world models can be remarkably accurate; as the program progresses we can tackle increasingly darker gray parts of the economy.  We hope that the COSMIC architecture can speed up the process so that we can extend this to other parts of the economy as quickly as possible. 

Scaling the learning and meta-learning loops together provides a route to the expansion of model scope. The meta-learning loop develops, connects and tests economic mechanisms; the learning loop learns from the resulting simulated economies, building capabilities shared across markets, sectors, and geographies. Each application thus contributes mechanisms and experience that can support the next. Our ambition is to make this progress cumulative, allowing computation to drive broader coverage and better predictions without a proportional increase in manual model development. Real-world evidence must establish whether these gains translate into better decisions, from a firm's investment to a country's economic strategy.

Our approach makes use of the extensive prior knowledge about the economy and all the available empirical data, at both the micro and macro levels.  It represents the known
parts of the economy as faithfully as possible, while using machine learning to understand the unknown parts of the economy as well as possible.  It embraces the fact that the economy is an evolving complex system and creates models that reflect this.

Building an economic world model that improves with compute and data could enable better forecasts and create a far deeper understanding of economic phenomena.  The resulting improvements in scientific knowledge would inform better decision making by governments, businesses, investors, and civil society.  It would allow businesses to better predict the consequences of policies, strategies and actions in order to choose those with the best outcomes, and allow governments to design better institutional structures and policies.  This could help guide us toward sustainable prosperity.

Our vision is that the approach outlined here will enable the computational advances that are revolutionizing fields across the sciences to revolutionize economics and the economy as well.

\bibliographystyle{plainnat}   % or abbrvnat
\bibliography{refs, arnau_do-not-edit}

\end{document}